\pdfoutput=1
\documentclass[a4paper, 10 pt, conference]{ieeeconf}
\IEEEoverridecommandlockouts
\usepackage{cite}
\usepackage{graphics} 
\usepackage{epsfig} 
\usepackage{mathptmx} 
\usepackage{times} 
\usepackage{amsmath} 
\usepackage{amssymb}  

\title{\LARGE \bf
Memory-Augmented MPC for Human-Following robot in Cluttered Environments
}

\author{Sukruthi Chidananda 
\thanks{*This work was not sponsored by any organization}
\thanks{Sukruthi Chidananda is with the University of Michigan, Ann Arbor, USA.
        {\tt\small sukruthi@umich.edu}}}

\begin{document}
\maketitle
\thispagestyle{empty}
\pagestyle{empty}

\begin{abstract}
This study introduces Memory-Augmented Model Predictive Controller (MAMPC), which enhances safe navigation in cluttered environments during human-following scenario by utilizing a buffer of previous optimal control inputs and their associated costs. By strategically reusing partial solutions and refining critical segments of the prediction horizon in real time, MAMPC demonstrates superior obstacle anticipation and collision avoidance compared to traditional Model Predictive Controllers across various complex scenes.
\end{abstract}

\section{Introduction}
As robotics systems expand rapidly in human-centered environments, the ability to navigate safely and socially becomes critical. Human-aware navigation systems improve natural collaboration and foster trust between humans and robots by adhering to social norms and maintaining safe interactions \cite{salvini2022safety,lehmann2020should,Kirby2018,barnaud:hal-01082517}.

A key application of such systems is in human-following robots, which must continuously track unpredictable human motion, maintain interpersonal distance, and avoid static and dynamic obstacles \cite{Islam2019PersonFollowing}. Previous studies have explored various following configurations, including front-following \cite{gao2025large}, back-following, and side-by-side formations \cite{article}. In this work, we focus on a back-following configuration, where the robot maintains a safe following distance behind the human, an approach well-suited for shared and cluttered environments. Although socially aware navigation has advanced in recent years, most existing systems struggle to adapt in real time to rapidly changing behaviors and environments. \cite{peng2023human,sharma2021human} This limitation is particularly concerning in high-risk or crowded settings, where delayed or rigid responses can compromise both safety and trust.

Although traditional controllers such as the proportional integral derivative and linear quadratic regulator provide stability in structured environments \cite{8927059,8667170}, their reactive nature limits effectiveness in dynamic tasks centered on humans. Model Predictive Control (MPC) improves on this by optimizing control inputs over a finite horizon, while enforcing constraints such as personal space and collision avoidance. However, MPC continues to struggle in cluttered or fast-changing environments where the update frequency is insufficient to accommodate environmental changes, often resulting in delayed or erratic behavior \cite{Schwenzer2021}.

To address these challenges, we propose a \textit{Memory-Augmented Model Predictive Controller} (MAMPC), which retains the structure of traditional MPC while integrating a sliding window of previously optimized control inputs and costs. This design introduces a form of buffer memory that improves responsiveness and trajectory coherence in fast-changing environments. Simulation results in obstacle-rich setting, show that MAMPC achieves smoother control behavior and reduced computational variance compared to standard MPC.

\section{Simulation and Human-Robot Setup}
\subsection{Simulation environment}
\begin{figure}[htbp]
\centerline{\includegraphics[width=1.0\linewidth, height=3.5cm]{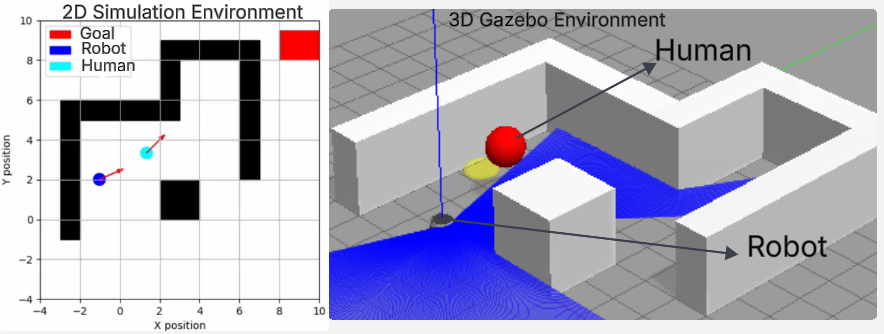}}
\caption{2D and 3D Simulation environment consisting of the robot, human and obstacles.}
\label{fig5}
\end{figure}

Initial experiments were conducted in a 2D simulation environment using geometric abstractions of robot, human, and obstacles. This environment was later extended to a 3D Gazebo simulation incorporating the social force model \cite{Gao2020} and Freight100 robot for realistic evaluation as shown in Fig.~\ref{fig5}.

\subsection{Hardware specifications}
The Freight100 robot is equipped with a laser scanner and a 6-axis Inertial measuring unit (IMU), which support localization and motion estimation. \cite{Freight100Base2020} To enhance perception capabilities, an Intel RealSense D455 RGB-D camera is mounted, providing depth information for obstacle detection and tracking in environments as shown in Fig. 2.

 \begin{figure}[htbp]
\centerline{\includegraphics[width=0.3\textwidth]{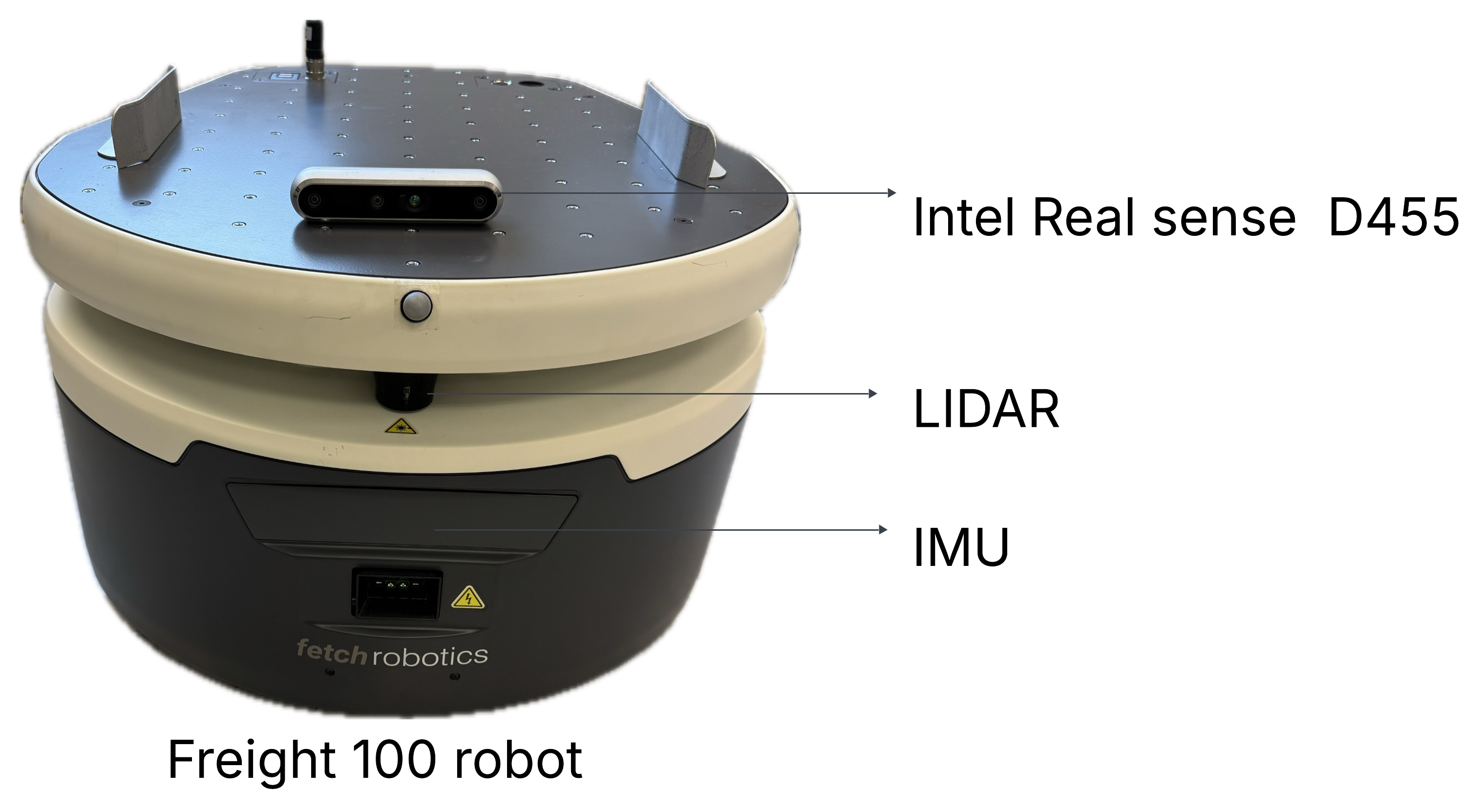}}
\caption{Freight100 robot equipped with a lidar, camera, and a IMU.}
\label{fig3}
\end{figure}

\subsection{Personal Space Modeling}

Maintaining appropriate interpersonal distance is essential for safe and socially acceptable human–robot interaction. Based on proxemics theory \cite{10.1007/11504894_18}, interpersonal space is categorized into intimate (0–0.5 m), personal (0.5–1.2 m), social (1.2–3.6 m), and public (\(>\) 3.6 m) zones. For this study, the intimate and personal zones are merged into a single elliptical region centered on the human, aligned with their heading and bounded by sensor limitations.

\begin{figure}[htbp]
\centerline{\includegraphics[width=0.55\textwidth]{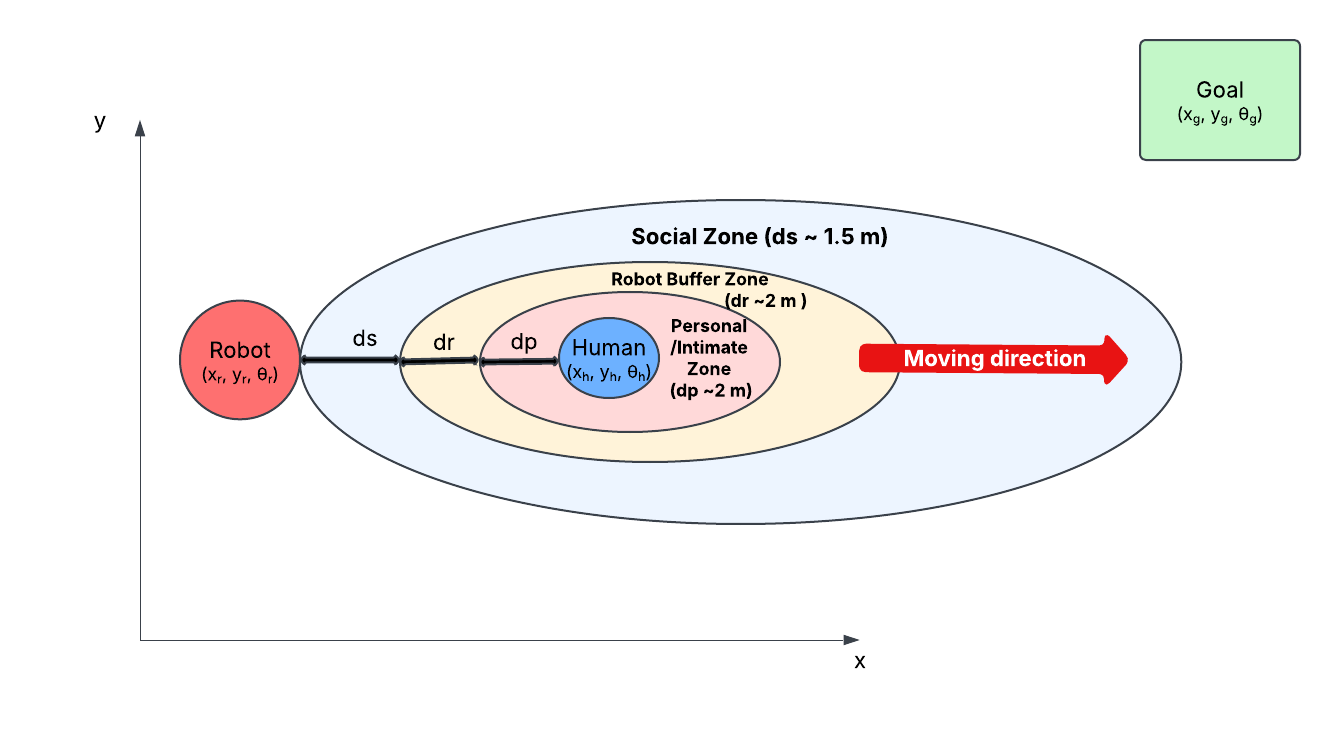}}
\caption{Custom elliptical personal space model highlighting the personal (\(d_p\)), robot buffer (\(d_r\)), and social (\(d_s\)) zones for human-robot interactions.}
\label{fig1}
\end{figure}

Beyond interpersonal spacing, robot dynamics also influences safe following behavior.  The Freight100 robot has a maximum velocity of 1.5 m/s \cite{Freight100Base2020}, resulting in a braking distance of 1.8 m and a deceleration rate of 0.63 m/s\(^2\). This necessitates an additional buffer zone for safe stopping. The resulting interaction zones, shown in Fig. \ref{fig1}, are defined as:
\begin{itemize}
    \item \textbf{Personal Zone (\(d_p\))}: Immediate vicinity of the human where close interactions are avoided.
    \item \textbf{Robot Buffer Zone (\(d_r\))}: Accounts for the robot’s stopping distance to prevent collisions.
    \item \textbf{Social Zone (\(d_s\))}: A broader region supporting cooperative behavior and motion.
\end{itemize}

\subsection{Sensor and Visibility Regions}

\begin{figure}[htbp]
\centerline{\includegraphics[width=0.35\textwidth]{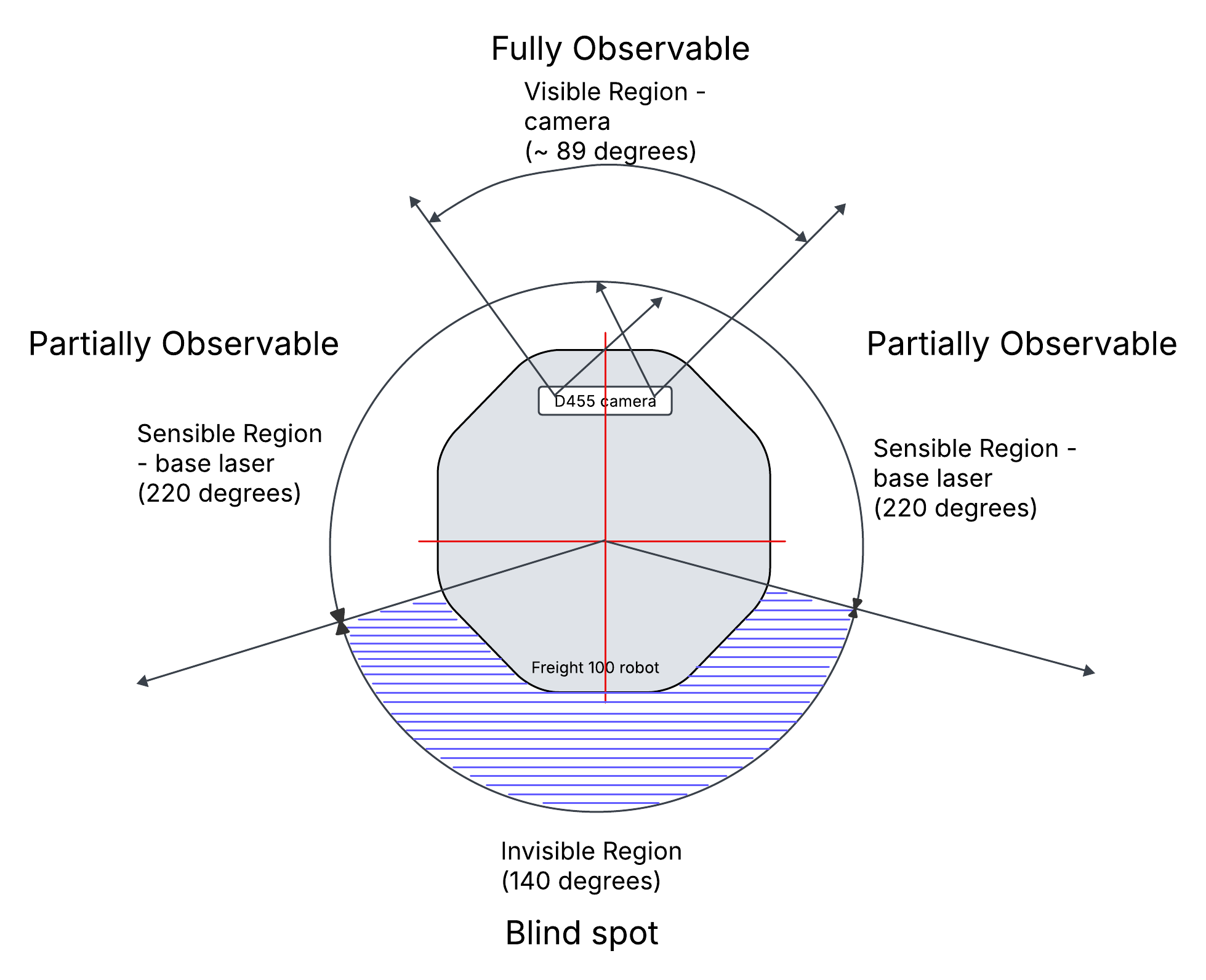}}
\caption{Sensor field of view and visibility regions illustrating fully observable, partially observable, and blind regions.}
\label{fig2}
\end{figure}

Accurate perception within the sensor’s field of view (FoV) is essential for reliable obstacle avoidance and human tracking. The environment is divided into three visibility regions, as shown in Fig. \ref{fig2}:

\begin{itemize}
\item \textbf{Fully Observable:} The human and obstacles are clearly within sensor range and FoV.
\item \textbf{Partially Observable:} Visibility is limited due to occlusions or range constraints.
\item \textbf{Blind Spot:} Outside the sensor’s coverage, requiring predictive tracking.
\end{itemize}

The detection algorithm operates reliably in fully observable regions. When the human moves into a partially observable area or blind spot, the robot performs a clockwise rotation until visibility is restored.

\subsection{Human Detection and Tracking}

Human detection and tracking are performed on RGB-D frames from the Intel RealSense D455 camera using YOLOv11 \cite{ultralytics2023yolo}. For each individual detected, 2D keypoints of the shoulders and hips are extracted to estimate the body pose. Given a keypoint at the pixel \((u, v)\) with the corresponding depth \(d\), its 3D coordinates in the camera frame are computed as:

\begin{equation}
X = \frac{(u - c_x) \cdot d}{f_x}, \quad Y = \frac{(v - c_y) \cdot d}{f_y}, \quad Z = d,
\end{equation}

where \((f_x, f_y)\) and \((c_x, c_y)\) are the camera's intrinsic parameters.  The resulting 3D keypoints are transformed into the robot’s base frame \((X,Y,Z)\) using known extrinsic calibration. The heading \(\theta\) is determined using body orientation estimation methods described in \cite{wu2020mebow}. For simplicity, we only consider the 2D planar coordinates and orientation \((X, Y, \theta)\).

\section{Formulation of MAMPC}

\subsection{Problem Setup}
Consider a 2D cluttered environment \(W \subset \mathbb{R}^2\) with \(N_o\) obstacles, where the human and robot states are represented in \(SE(2)\)\footnote{\(SE(2)\) space denotes the Special Euclidean group in 2D, representing 2D position and orientation \((x, y, \theta)\).}. A human agent \(H\) moves from an initial state \((x_i, y_i, \theta_i)\) toward a goal \((x_g, y_g, \theta_g)\), while a holonomic robot initialized at \((x_r, y_r, \theta_r)\) follows without colliding. At each timestep \(t\), the robot moves with linear and angular velocities \((v_t, w_t)\) and corresponding accelerations \((\alpha_t, \omega_t)\). It maintains a distance \(d \in [d_{\min}, d_{\max}]\) from the human, where:
\begin{equation}
    d_{\min} = d_p + d_r, \quad d_{\max} = d_p + d_r + d_s
\end{equation}
\(d_p\), \(d_r\) and \(d_s\) in the above eq. (2) are defined in Fig. \ref{fig1}. Based on the above, the following assumptions are made:
\begin{itemize}
    \item  The robot does not know the human's goal and infers motion based on observations.
    \item  The robot has a priori map of static obstacles.
    \item  If the human's speed exceeds the robot’s maximum, the robot moves to the last observed human position and waits until perceived again.
\end{itemize}

\subsection{Sliding Window Approach}

To enhance responsiveness in dynamic, obstacle-rich environments, MAMPC extends standard MPC with a \emph{sliding window} buffer that retains a subset of previously optimized control inputs and their associated collision costs.

Within each prediction horizon \(H_{pred}\), a sliding window of size \(s_w < H_{pred}\) retains recent pairs \(\{(u_i, c_i)\}\), where \(u_i\) denotes the control input and \(c_i\) the corresponding collision cost at timestep \(i\). When elevated \(c_i\) values are detected, the controller utilizes this buffer to refine high-risk segments by adjusting \(u_i\), and subsequently re-optimizes over the full horizon. At each iteration, the window advances, incorporating new predictions and recalculating optimized actions accordingly. This mechanism enables anticipatory obstacle avoidance, faster adaptation to environmental changes, and smoother trajectory generation.

For efficient performance of MAMPC the choice of \(s_w\) is critical. Larger window yields diminishing returns, while a smaller window may fail to anticipate imminent obstacles. The optimal value of \(s_w\) is empirically selected based on accuracy and responsiveness.

\subsection{Mathematical Formulation}

At each timestep, the robot computes an optimal control sequence \(u^* \in U\) by minimizing the cumulative discounted cost over the prediction horizon:
\begin{equation}
u^* = \operatorname*{argmin}_{u \in U} \sum_{k=1}^{H_t} \gamma^k J(Q^{k+1}),
\end{equation}
where \(Q^{k+1}\) is the predicted state at timestep \(k+1\), \(J(\cdot)\) is the cost function, \(H_t\) is the number of optimization steps, and \(\gamma \in [0,1]\) is the discount factor prioritizing near-future decisions.

The control sequence is defined as:
\begin{equation}
u = \{u_1, u_2, \dots, u_{H_{pred}}\}.
\end{equation}

The optimization is subject to the following constraints:
\begin{align}
&h_{\text{stayClose}}(q_r^{k+1}, q_h^{k+1}) \leq 0, \quad  \\
&C(q_r^{k+1}, q_h^{k+1}) \leq 0, \quad  \\
&C(q_r^{k+1}, N_o^{k+1}) \leq 0, \quad
\end{align}

Here, \(q_r^{k+1}\) and \(q_h^{k+1}\) denote the predicted states of the robot and human, respectively. Eq. (4) enforces the interpersonal distance constraint between the robot and human, while Eq. (5) and Eq. (6) ensure collision avoidance with the human and surrounding obstacles.

\section{Results}

\subsection{Relative Distance Tracking}

\begin{figure}[htbp]
\centerline{\includegraphics[width=0.5\textwidth]{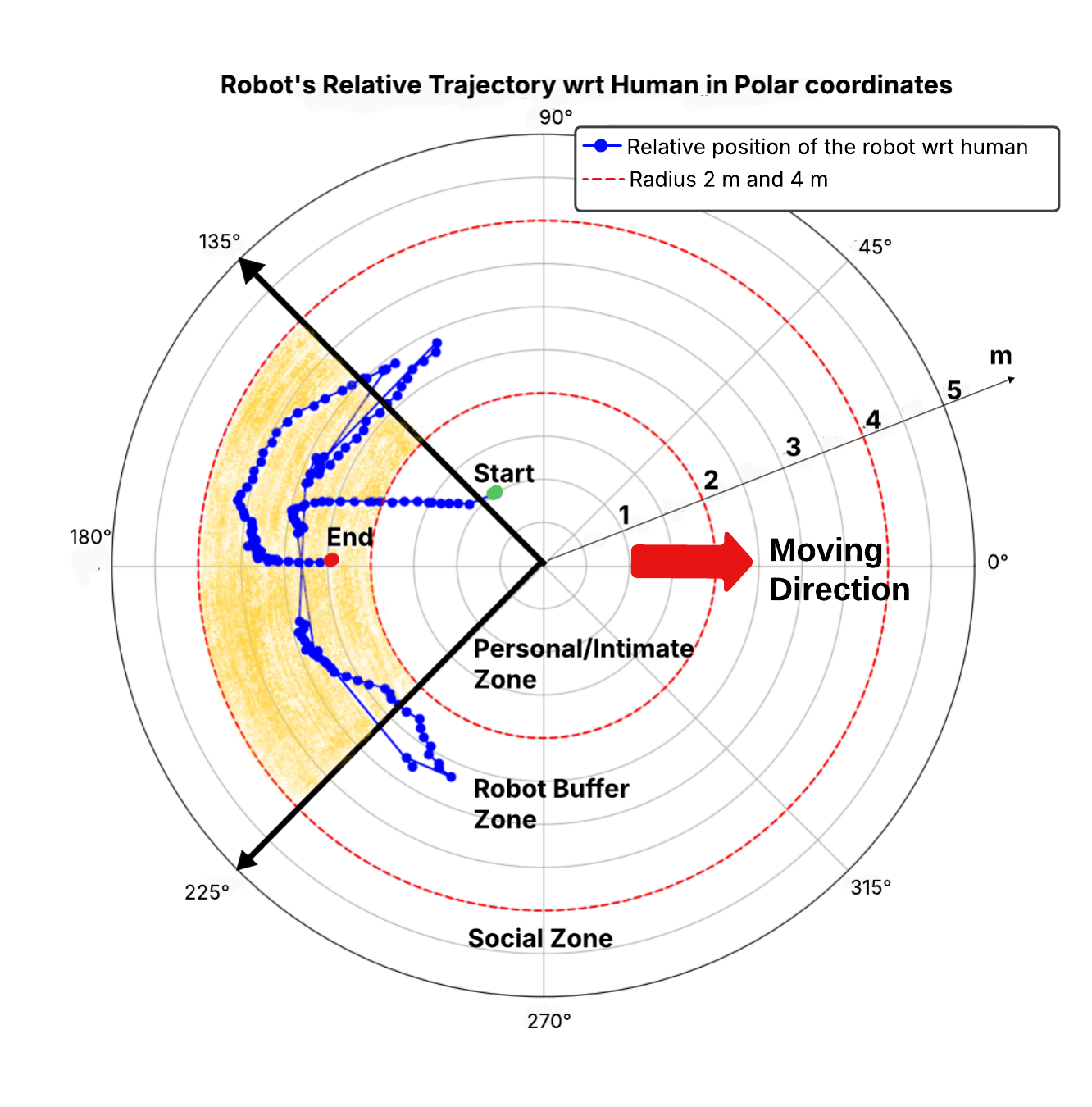}}
\caption{Polar plot of the robot’s trajectory relative to the human, with 2–4 m safe following distance indicated by the yellow band. Red lines mark the boundaries of interaction zones.}
\label{fig7}
\end{figure}

MAMPC is evaluated using a polar plot to visualize directional and distance-based behavior in human-following scenarios. Fig.~\ref{fig7} shows the robot’s position relative to the human in polar coordinates, with 0° aligned to the human's moving direction. Dashed red circles at 2 and 4 m define the boundaries of the safe following zone, highlighted by a yellow band to indicate the desired following distance.

The robot initially operates within 2 m for about 20 timesteps before stabilizing in the 2–4 m zone. Across all trials, the robot maintains an average distance of 2.5±0.3 m, demonstrating consistent and reliable distance tracking.

\subsection{Obstacle-Rich Navigation Scenarios}

\begin{figure}[htbp]
\centerline{\includegraphics[width=0.5\textwidth]{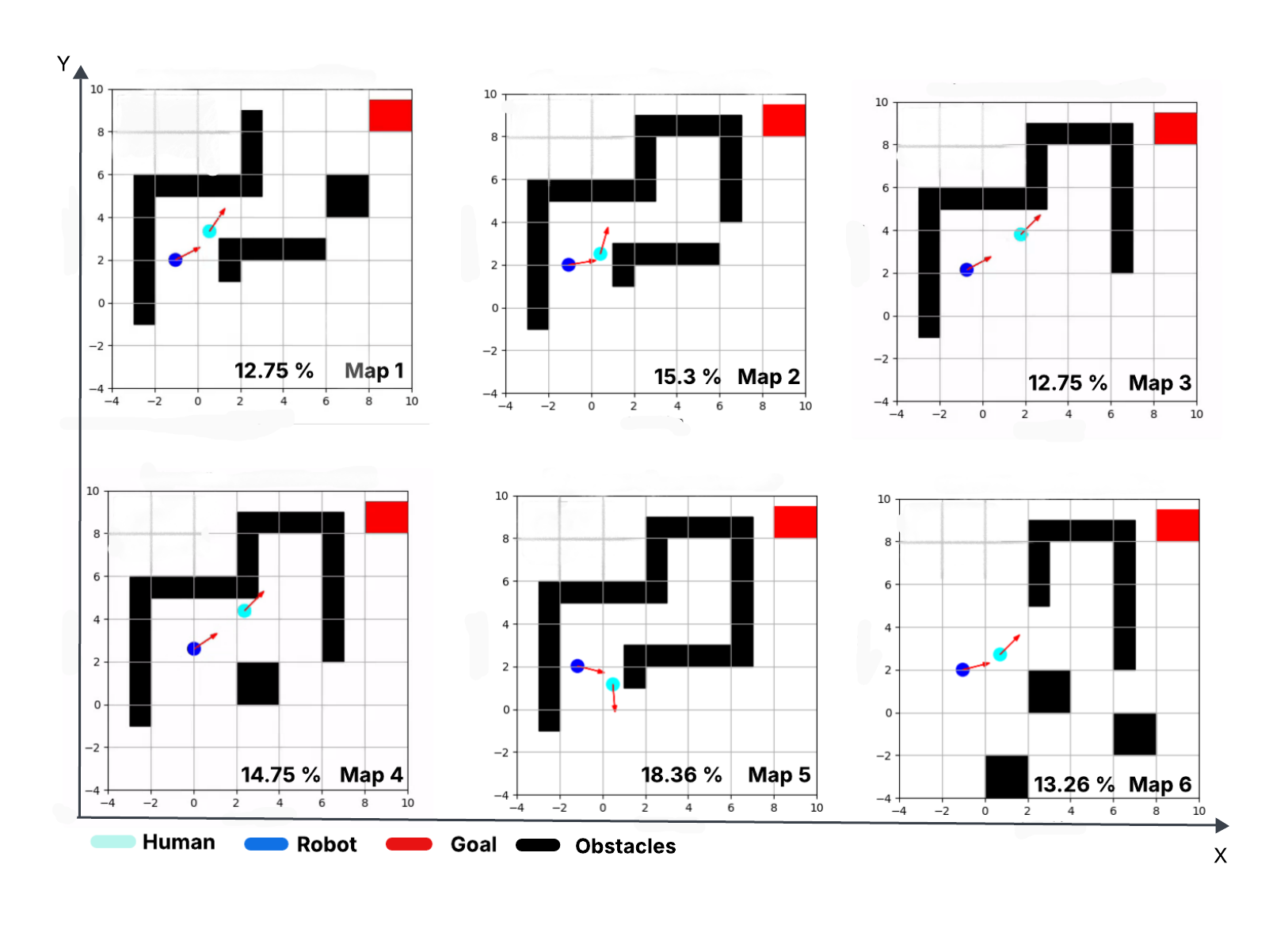}}
\caption{Maps with varying obstacle densities, designed to evaluate navigation through narrow passages, occlusions, and cluttered regions.}
\label{fig8}
\end{figure}

To assess robustness under environmental complexity, we tested both controllers in six environments of increasing obstacle density as shown in Fig.~\ref{fig8}. These scenarios emulate real-world navigation challenges, such as narrow passages and occlusions. Performance metrics are reported in Table~\ref{Table70}.

\begin{table}[htbp]
\caption{Performance Comparison between MPC and MAMPC}
\label{Table70}
\centering
\includegraphics[width=0.5\textwidth]{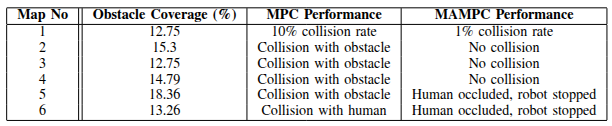}
\end{table}
\subsection{Performance Comparison}
MPC frequently fails in high-density environments (\(>\)12\% coverage), leading to collisions with either obstacles or the human, and achieves only a 20\% overall success rate. In contrast, MAMPC demonstrates significantly improved performance, achieving 98\% success rate. Both controllers were evaluated over $150$ trials conducted across six distinct obstacle environments.

These improvements can be attributed to the incorporation of a \textit{sliding window} buffer, which enables anticipatory corrections and enhances trajectory coherence. MAMPC demonstrates superior adaptability in unpredictable settings, fulfilling its design goal of smoother and safer navigation.

\subsection{Runtime Efficiency}

The runtime per control step was evaluated for both controllers. Table~\ref{tab:runtime_performance} summarizes the average, standard deviation, maximum, and minimum computation times over the full trajectory for MPC and MAMPC.

\begin{table}[htbp]
\centering
\caption{Runtime Performance Comparison Between MAMPC and MPC}
\label{tab:runtime_performance}
\begin{tabular}{|l||c|c|c|c|}
\hline
\textbf{Controller} & \textbf{Avg (s)} & \textbf{Std (s)} & \textbf{Max (s)} & \textbf{Min (s)} \\
\hline
MAMPC & 0.0874 & 0.0110 & 0.1274 & 0.0693 \\
MPC   & 0.0949 & 0.0114 & 0.1477 & 0.0761 \\
\hline
\end{tabular}
\end{table}

This reduction in computational variance supports the claim that MAMPC slightly improves runtime stability, contributing to its suitability for real-time deployment in dynamic environments.

\section{Conclusion}

This work presents MAMPC, a memory-augmented model predictive controller for safe and adaptive human-following navigation in obstacle-dense environments. Simulation results demonstrate that MAMPC improves upon standard MPC by enhancing distance regulation, reducing collisions, and lowering runtime variability.

Polar plot analysis confirmed that the robot consistently maintained a safe trailing distance (2.5±0.3 m). In obstacle-rich environments, MAMPC achieved a 98\% success rate by proactively halting or re-planning during occlusions. Runtime evaluations further support its feasibility for real-time applications, showing improved stability and efficiency.

These findings highlight MAMPC’s ability to anticipate obstacles, refine control actions, and operate reliably in uncertain, cluttered scenarios. Future work will focus on hardware implementation, robust occlusion prediction, and scalability to multi-agent interactions.


\section*{Acknowledgment}
The author would like to thank Dr. Marvin Cheng and Dr. Christoforos Mavrogiannis
 for their invaluable guidance and insightful discussion throughout this research.
\addtolength{\textheight}{-12cm} 
\bibliographystyle{IEEEtran}
\bibliography{references}

\vspace{12pt}
\end{document}